\documentclass{article}

\PassOptionsToPackage{numbers, compress}{natbib}

\usepackage[final]{neurips_2026_vericode_competition}

\usepackage[utf8]{inputenc} 
\usepackage[T1]{fontenc}    
\usepackage{hyperref}       
\usepackage{url}            
\usepackage{enumitem}       
\usepackage{booktabs}       
\usepackage{amsmath}        
\usepackage{amsfonts}       
\usepackage{nicefrac}       
\usepackage{microtype}      
\usepackage{xcolor}         
\usepackage{placeins}       
\usepackage{longtable}      
\usepackage{array}          
\usepackage{graphicx}       

\title{UnderPar: A Budget-Capped LLM Agent Harness\\for Lean Proof Optimization}

\author{%
  Xinyu Guo \quad Zelin Zhao \quad Cassie S. Mitchell \quad Yongxin Chen \\
  Georgia Institute of Technology, Atlanta, GA, USA \\
  \texttt{\{xguo381, zelin\}@gatech.edu}
}

\begin{document}

\maketitle

\begin{abstract}
  We present UnderPar, our entry to the closed-source track of the Lean Refactor Arena. It shortens Lean~4
  proofs and reduces their elaboration cost while preserving their statements, under a model budget of US\$3
  per problem at OpenRouter list prices. Three agents using Claude Opus~5.5 propose patches. A patch must compile on every listed toolchain
  and improve the local score. The harness rests on three ideas. First, the \emph{delta
  conversation}: within a cached conversation, later turns append only new information.
  Across two successive runs on the same 47 problems, the run with delta conversations used 24\% more input tokens
  per call at about 10\% lower mean input cost. Uncached input billed at the standard rate fell from 5{,}793 to
  175 tokens per call. Second, a \emph{rule-based search that calls no model}: eight families of text edits, each kept only
  if Lean accepts it and the score rises, lift the mean score of 47 problems from 33.2 to 39.8 before the first model call. Third, we use \emph{category-specialized agents}
  across six corpora (Strata, PhysLib, CSLib, ArkLib, LeanPool and PutnamBench). On 18 benchmark problems,
  four recipe variants differed by at most 1.7 points in overall mean score and by up to 10.8 points in the
  three-problem category means. Our final submission includes 47 proofs from the reported run and 13 from earlier runs.
  Each was generated from its original benchmark proof under a US\$3 model budget.
  Together they achieved a combined leaderboard score of 84.71\%
  (length reduction 74.04\%, heartbeat reduction 80.08\%, zero-shot 100\%). Code: \url{https://github.com/Xinyu-XC/underpar}.
\end{abstract}

\section{Approach}
\label{sec:approach}

\begin{figure}[!ht]
  \centering
  \includegraphics[width=0.78\linewidth]{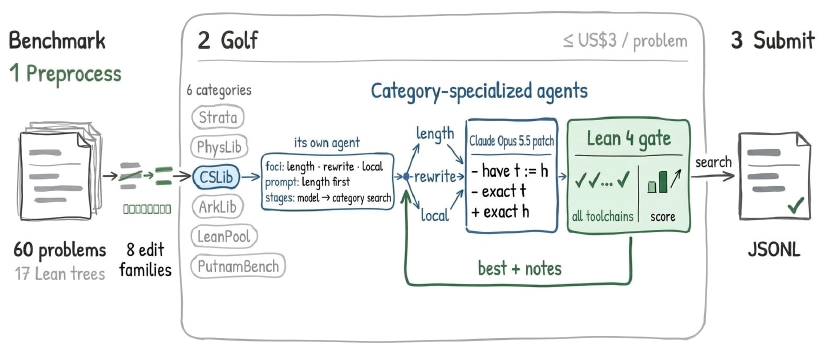}
  \caption{The UnderPar pipeline. Preprocessing edits each proof by rule, with no model. In the golf step, three agents
  propose patches through one model, and the Lean gate keeps a patch only if the proof compiles on every listed
  toolchain and scores higher; the promoted proof and the agents' notes go back to all agents.}
  \label{fig:pipeline}
\end{figure}

UnderPar searches for improvements to each proof under its fixed statement. A change is kept only when
it compiles on every toolchain the problem lists and scores higher by the Arena's formula~\citep{lu2026lean},
computed locally. The
model proposes edits; it never judges them. Figure~\ref{fig:pipeline} shows the pipeline. Two other entries to the
Arena are reported in~\citep{cheng2026compile, milikic2026verified}.

\paragraph{Repeated input.} An agent that works in turns reads almost the same context on every turn. In the first
version of our harness each turn's message was sent in full, and the part the provider's cache did not cover was
billed at the standard input rate on every call: 5{,}793 of a call's 16{,}152 input tokens, and 76\% of its input cost
(Table~\ref{tab:deltacost}). A delta conversation (Section~\ref{sec:delta}) reuses the cached prefix on later turns.

This report makes three contributions, each backed by measurements in Section~\ref{sec:dev}.
\textbf{(1)~Delta conversations} (Section~\ref{sec:delta}, Figure~\ref{fig:delta}), which reuse cached history across turns.
\textbf{(2)~A rule-based search that calls no model} (Section~\ref{sec:search}), which gives score at no model
cost: two of its eight edit families give 44\% of the improvements for 3\% of the compiles.
\textbf{(3)~Category-specialized agents} (Section~\ref{sec:recipes}): we configure the stages, foci and prompt
by corpus. In an 18-problem comparison, four variants differed by up to 10.8 points in a category mean.
We first describe where the money goes, which is the agents, the delta conversation and the ledger
(Sections~\ref{sec:agents}--\ref{sec:spend}), and then the steps around them.

\subsection{Score and measurement}
\label{sec:score}

\paragraph{The score as a price list.} Let problem $i$ list the toolchains $V_i$ and have a reference proof of $L_0$
tokens and $H_0$ heartbeats. A proof $\pi$ of $L(\pi)$ tokens and $H(\pi)$ heartbeats scores
\begin{equation}
  s_i(\pi) = \frac{100}{3}\biggl[\Bigl(1-\frac{L(\pi)}{L_0}\Bigr) + \Bigl(1-\frac{H(\pi)}{H_0}\Bigr)
             + \frac{1}{|V_i|}\sum_{v\in V_i}\mathbf{1}\bigl[\pi\text{ compiles on }v\bigr]\biggr],
  \qquad S = \frac{1}{N}\sum_{i=1}^{N} s_i(\pi_i),
  \label{eq:score}
\end{equation}
where $S$ is the entry's score over the $N=60$ problems. The terms are not clamped, so a proof that elaborates more
slowly than the reference has a negative heartbeat term. An edit that keeps every toolchain and changes the length by
$\Delta L$ and the heartbeats by $\Delta H$ changes the score by
\begin{equation}
  \Delta s = -\frac{100}{3}\Bigl(\frac{\Delta L}{L_0}+\frac{\Delta H}{H_0}\Bigr),
  \label{eq:deltas}
\end{equation}
so the score increases exactly when $\Delta L/L_0+\Delta H/H_0<0$. The prompt states both rates,
$100/(3L_0)$ points per token and $100/(3H_0)$ per heartbeat, so an agent can tell whether a longer but cheaper
closer pays: with $L_0=400$ and $H_0=12{,}000$, three more tokens that save 1{,}500 heartbeats give
$\Delta s=-0.25+4.17=3.92$. Losing one of two listed toolchains costs $16.7$ points, so no step trades a toolchain
away.

\paragraph{Tokens and heartbeats.} The Arena's tokenizer is not published, so we count tokens with a lexer fitted to
41 official (proof, length) pairs: it is exact on 21 of them, with a mean absolute error of 1.3 tokens. Heartbeats
are read from \texttt{\#count\_heartbeats} with \texttt{Elab.async} off. The reference $H_0$ is the benchmark's original proof measured the same way on the
same tree.

\paragraph{Lean environment and the measured toolchain.} We build one Lean~4~\citep{moura2021lean4} tree per (corpus, toolchain) pair in the
benchmark's \texttt{version\_info}, at the listed commit (17 trees; the PutnamBench trees provide Mathlib~\citep{mathlib2020} at the
listed revision). The Arena counts heartbeats on the newest toolchain a problem lists, and problems of one corpus do
not all list the same newest toolchain. The harness therefore groups the problems of a category by their newest
listed toolchain and runs one sub-run per group, with that toolchain's tree as the measured one and the other listed
trees as checks. One fixed tree per corpus would put 21 of the 60 problems on an older toolchain than the one the Arena measures.

\subsection{Golf agents: what a turn is}
\label{sec:agents}

The golf step of Figure~\ref{fig:pipeline} is where the model is called. Three agents work on a problem at the same
time. They share one current best proof, one list of notes and one spending cap, and differ in their focus. By
default one cuts heartbeats without giving back length (\emph{speed}), one restructures for fewer tokens
(\emph{length}) and one golfs the current best in place (\emph{local}); CSLib and PhysLib take other foci
(Section~\ref{sec:recipes}, Appendix~\ref{app:foci}). Each agent works in up to eight sessions of up to fourteen
turns, subject to the remaining budget.

\paragraph{What an agent reads.} The three agents share a system prompt, allowing them to reuse its cached prefix. It holds the rules a candidate must obey, the tools, the
lessons, and the problem: the fixed statement, the original proof, $L_0$, $H_0$, the listed toolchains and
Equation~\eqref{eq:score} with the problem's exchange rates. At each turn the agent has access to its focus, the notes
of all agents, the current best proof with its score, the results of the agent's last turns, and a budget line: how
much of the cap is left and how many calls that buys. The budget line replaced a turn counter. With the counter,
agents planned for fourteen turns while the cap allowed about seven, and in 21 problem runs only 2 first turns
measured a candidate.

\paragraph{What an agent replies.} A reply is a short plan, one JSON block with up to six actions, and the candidate
proofs the actions refer to. \texttt{measure} compiles a complete candidate on the measured toolchain and scores it.
\texttt{probe} compiles a body that may still hold \texttt{sorry}, to read a goal or an error. \texttt{fill} takes a
skeleton with up to four \texttt{sorry} holes; one helper call per hole proposes up to three closers and the
best-scoring one is kept. Other actions search the Lean sources or leave a note. A single reply can propose several candidates for parallel compilation.

\paragraph{Candidates as patches.} A candidate is either a whole proof body or a patch: a list of pairs
(\emph{replaced text}, \emph{replacement}) applied in order to the current best. A whole body costs its full length in output tokens
and a patch only the lines it changes, so a reply may carry one whole body and any number of patches.

\paragraph{Promotion.} A measured candidate must pass the Arena's filter of forbidden constructs and compile on the
measured toolchain. If it scores higher than the current best, it is compiled on every other listed toolchain; one
failure there and it is not promoted. Under the problem's lock the score is compared once more, since another agent
may have promoted a better proof meanwhile.

\paragraph{Notes.} Any agent can leave a note of up to 1{,}500 characters. Every agent of the problem sees the last
40 notes in every turn, so one agent's findings reach the other two without another model call.

\paragraph{Lessons.} The prompt carries 29 general golfing lessons, written from our warm-up runs; they name no
benchmark theorem and quote no proof. It also carries pattern rules, each with a trigger on the text of the start
proof; only the rules whose trigger fires are shown.

\subsection{Delta conversations: reusing cached context}
\label{sec:delta}

\begin{figure}[!ht]
  \centering
  \includegraphics[width=0.72\linewidth]{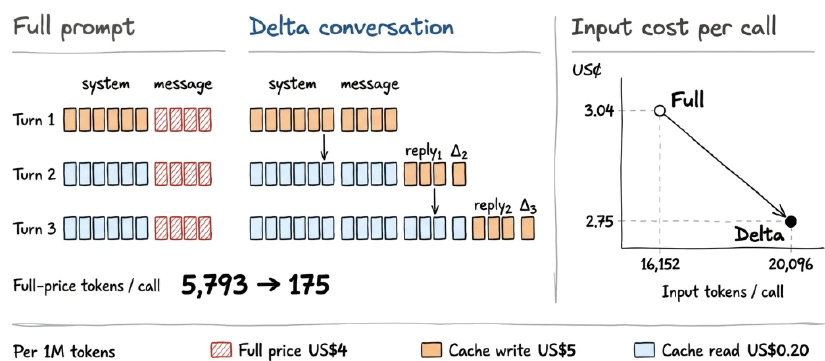}
  \caption{Delta conversations. Left: the full prompt repeats the turn message. Middle: the delta conversation reuses the
  cached prefix and appends the last reply and new information ($\Delta$). Right: mean input tokens and input
  cost per call in the two runs (Table~\ref{tab:deltacost}).}
  \label{fig:delta}
\end{figure}

Repeated context contributes to the input costs of multi-turn agents~\citep{zhao2026cost}. In a delta
conversation, the harness appends new information after a stable prefix so the provider can bill reused
tokens at the cache-read rate (Figure~\ref{fig:delta}).

A provider's cache matches prefixes: a prompt is read from the cache only up
to the first byte that differs from an earlier one. The full turn message begins with the notes and the current
best, which change, which limits reuse of the turn message when that prefix changes. A delta conversation is append-only: what
was sent stays byte-identical, and each turn only adds to the end.

Let a piece of context of $n$ tokens be needed on $k$ turns, and let
$p_{\mathrm{in}}$, $p_{\mathrm{w}}$ and $p_{\mathrm{r}}$ be the prices of a plain input token, a cache write and a
cache read. For a passage billed at the standard rate on each of $k$ turns in the full prompt, or written once and read from cache on the remaining $k-1$ turns, the respective costs are:
\begin{equation}
  C_{\mathrm{full}} = k\,n\,p_{\mathrm{in}}, \qquad
  C_{\Delta} = n\bigl(p_{\mathrm{w}}+(k-1)\,p_{\mathrm{r}}\bigr), \qquad
  C_{\Delta}<C_{\mathrm{full}} \iff k>\frac{p_{\mathrm{w}}-p_{\mathrm{r}}}{p_{\mathrm{in}}-p_{\mathrm{r}}}.
  \label{eq:paytwice}
\end{equation}
At our prices, $(p_{\mathrm{in}},p_{\mathrm{w}},p_{\mathrm{r}})=(4,\,5,\,0.20)$ dollars per million tokens, the
threshold is $1.26$. Text used once costs a quarter more, text used twice already costs a third less, and
$C_{\Delta}/C_{\mathrm{full}}$ tends to $p_{\mathrm{r}}/p_{\mathrm{in}}=1/20$ as $k$ grows. Figure~\ref{fig:turns}
shows the observed mean input costs by turn in the two runs.

Each conversation starts with a full turn message. Until the next restart, each turn appends one
short user message $\Delta$: the results of the last turn, the current best if it changed, the notes the agent has
not seen, and the budget line. The agent's earlier
replies go back as plain text, never with their thinking. To stay short, the full prompt showed only the last three
turns of a session in full and older ones as one line each. Within a delta conversation the earlier turns remain available. Cache markers on the system prompt and the last user message allow the provider to reuse the matching prefix.

A conversation starts again from the compact full prompt when a new session begins, a call fails or is refused, the
system prompt or the effort changes, the system prompt and the conversation together pass 100\,kB, or the
reservation for the next call (Section~\ref{sec:spend}) no longer fits the problem's remaining cap.

\subsection{Spend control}
\label{sec:spend}

The ledger checks the remaining budget before sending each model call. For a call with a prompt of $b$ bytes and an
output bound of $m$ tokens it reserves
\begin{equation}
  r = p^{\max}_{\mathrm{in}}\,b + p_{\mathrm{out}}\,m, \qquad p^{\max}_{\mathrm{in}}=\max(p_{\mathrm{in}},\,p_{\mathrm{w}}),
  \label{eq:hold}
\end{equation}
where the prices are in dollars per token. The byte count gives a conservative input-token bound for the prompt text. Let
$S_i$ be what problem $i$ has spent, $R_i$ its open reservations and $B$ the cap. A call is sent only if
$S_i+R_i+r\le B$. Near the cap the ledger shrinks the output bound to
what fits,
\begin{equation}
  m^{\ast}=\min\Bigl\{m_{\max},\ \Bigl\lfloor\frac{B-S_i-R_i-p^{\max}_{\mathrm{in}}\,b}{p_{\mathrm{out}}}\Bigr\rfloor\Bigr\},
  \label{eq:fit}
\end{equation}
and sends the call only if $m^{\ast}\ge m_{\min}$, since a shorter bound would mostly produce cut-off replies. We
use $B=\text{US\$}3$, $p^{\max}_{\mathrm{in}}=\text{US\$}5$ and $p_{\mathrm{out}}=\text{US\$}20$ per million,
$m_{\max}=16{,}000$ and $m_{\min}=6{,}000$.

After the reply, the reservation settles to the higher of the cost the provider reports and the list price of the
token counts it reports. A reply cut off at $m$ settles the same way and uses up the turn. A request that fails
without proof that it was not billed keeps its whole reservation. Only rate-limit and overload responses (HTTP 429,
503, 529) settle to zero and are sent again.

\subsection{Preprocessing and the rule-based search}
\label{sec:search}

Each proof first undergoes preprocessing without a model (step 1 of
Figure~\ref{fig:pipeline}). The benchmark's proofs are first cleaned: comments, trailing
spaces and blank lines are removed. None of them counts as a token, but the model would read them on every call.
The cleaned proof then goes through the rule-based search described next.

\paragraph{The rule-based search.} One search procedure serves preprocessing and every search stage of
Table~\ref{tab:recipes}. It works on the proof text and asks Lean two things only: whether a candidate compiles, and
what it costs. Each round has five steps.
\begin{enumerate}[leftmargin=1.6em, itemsep=1pt, topsep=2pt]
  \item \emph{Propose.} From the current best proof, generate single edits from the applicable edit families in
        Table~\ref{tab:moves}.
  \item \emph{Filter.} Keep a candidate only if it has fewer tokens than the current best, its brackets balance,
        and its text has not been compiled before. A form swap is the one exception to the length rule: it may keep
        the length and win on heartbeats.
  \item \emph{Schedule.} The families take turns, and each offers first the edit that saves the most tokens, so the
        few cheap edits with a high hit rate are not starved by the many long shots.
  \item \emph{Compile.} The batch is compiled in parallel on the measured toolchain. A candidate wins if it compiles
        and scores higher than the current best.
  \item \emph{Merge.} The winning edits that do not overlap are applied together, best first. If the merged proof
        does not compile or does not score higher, the list is halved and tried again. The merged proof replaces the
        current best only if it also compiles on every other listed toolchain, and the next round starts from it.
\end{enumerate}

\begin{table}[!ht]
  \caption{The eight edit families of the rule-based search. Each proposed single-edit candidate modifies the current best proof.}
  \label{tab:moves}
  \centering
  \small
  \begin{tabular}{@{}lp{0.44\linewidth}p{0.42\linewidth}@{}}
    \toprule
    Family & Edit & Example \\
    \midrule
    list  & drop one lemma from a tactic's lemma list, the whole list, or a named argument
          & \texttt{simp [a, b, c]} $\to$ \texttt{simp [a, c]} \\
    type  & drop the stated type of a \texttt{have}, or a type ascription
          & \texttt{have h : P := t} $\to$ \texttt{have h := t} \\
    line  & delete a line, alone or with everything nested under it
          & \\
    block & replace a line and its nested block, or the next 3, 6 or 9 lines, by one closing tactic
          & block $\to$ \texttt{grind} \\
    arms  & replace all arms of a case split by one closer
          & \texttt{cases h with \dots} $\to$ \texttt{cases h <;> grind} \\
    form  & try an alternative form of equal or shorter length
          & \texttt{simp only [} $\to$ \texttt{simp [}; \ \texttt{<|} $\to$ \texttt{\$} \\
    term  & replace a bracketed subterm by a placeholder or a one-tactic proof
          & \texttt{(f x y)} $\to$ \texttt{\_} or \texttt{(by grind)} \\
    token & delete a single token (CSLib and PhysLib, whose proofs are short enough to afford it)
          & \\
    \bottomrule
  \end{tabular}
\end{table}

The closing tactics, the case-split closers and the replacement terms differ by category; we chose them from how
often each tactic occurs in a category's original proofs (Appendix~\ref{app:search}).

Preprocessing uses a category-specific compile budget, ranging from 215 attempts per problem (PhysLib) to
2{,}880 (Strata). Each limit corresponds to about four core-hours at the category's median compile time. A candidate must beat the current best by at least 0.01 points, because the
heartbeat count of one proof differs by a few between identical compiles.

\subsection{Category-specialized agents}
\label{sec:recipes}\label{sec:tailor}

The benchmark draws its 60 problems, ten each, from six corpora: Strata (program verification), PhysLib (physics),
CSLib (computer science), ArkLib (cryptographic proof systems), LeanPool (assorted mathematics projects) and
PutnamBench (competition mathematics). Table~\ref{tab:recipes} gives the submitted configuration for each
corpus: the sequence of model and search stages, the agents' foci, the priority stated in the prompt, and the
information supplied before the first call.

\begin{table}[!ht]
  \caption{Category-specialized agents: what differs by category. \emph{Stages}: the sequence of model and search
  stages; a stage marked US\$1.50 has that budget ceiling, and all model stages of a problem share one cap.
  \emph{Prompt}: the priority the prompt states. \emph{Told first}: what the agents receive as a first note.}
  \label{tab:recipes}
  \centering
  \small
  \setlength{\tabcolsep}{4pt}
  \begin{tabular}{@{}lllll@{}}
    \toprule
    Category & Stages & Agents' foci & Prompt & Told first \\
    \midrule
    Strata      & model $\to$ search                         & speed, length, local   & default      & -- \\
    PhysLib     & model (US\$1.50) $\to$ search $\to$ model  & profile, speed, local  & default      & heartbeat profile \\
    CSLib       & model $\to$ category search (30 min)       & length, rewrite, local & length first & -- \\
    ArkLib      & model $\to$ search                         & speed, length, local   & default      & -- \\
    LeanPool    & model (US\$1.50) $\to$ search $\to$ model  & speed, length, local   & default      & -- \\
    PutnamBench & model $\to$ search                         & speed, length, local   & length first & -- \\
    \bottomrule
  \end{tabular}
\end{table}

\paragraph{Stages.} A model stage runs the golf agents of Section~\ref{sec:agents}. A search stage runs the
rule-based search of Section~\ref{sec:search} on the model's result, without the block family. CSLib's category
search is the same search with CSLib's tactic lists and single-token deletions, run for 30 minutes per problem.

\paragraph{Effort.} In every category, start proofs of 2{,}000 or more tokens are golfed at effort
\texttt{medium} and all others at \texttt{high}: on a long proof at \texttt{high}, a reply often spent its whole
output bound on thinking and returned no candidate (Appendix~\ref{app:effort}).

\paragraph{CSLib and PutnamBench: length first.} CSLib proofs already elaborated quickly, so we prioritized
shortening them: we assigned the agents length, rewrite and local foci and used a length-first prompt.
PutnamBench also uses a length-first prompt. On seven CSLib problems, we ran the default and customized agents
once each from the same previously optimized proofs, followed in both cases by CSLib's category search.
The customized agents gained 1.61 points per problem on average versus 1.32 for the defaults and scored higher
on five of seven problems. The observed 0.29-point difference is for the combined change in foci and prompt.

\paragraph{PhysLib: a heartbeat profile.} We chose a profiling focus and an initial heartbeat profile to direct
agents toward costly tactics. Before the first model call, the harness cuts the start proof after each top-level
tactic and compiles each prefix to estimate its cost. It also measures the statement alone, a
cost no proof can go below. The agents get the total, this floor and the three costliest tactics as a first note.
The default and customized agents obtained identical scores on both Pauli problems in our comparison.

\subsection{The submission}
\label{sec:submission}

For each problem the golfed proof is taken when its re-check on every listed
toolchain scores at least as high as the start; otherwise the start proof is kept. Every row is checked for an
unchanged statement and against the Arena's list of forbidden constructs before it is written.

\section{Models}
\label{sec:models}

All model-generated candidates come from Claude Opus~5.5 (\texttt{anthropic/claude-opus-5.5}). No other model is used:
there is no embedding model, reranker or judge, and preprocessing, the searches, scoring and the version checks are
Lean and Python only.

\begin{table}[!ht]
  \caption{Settings of Claude Opus~5.5 for the model stages. Thinking, effort and
  \texttt{max\_tokens} are request parameters of the provider's Messages endpoint; \texttt{max\_tokens} bounds
  thinking and answer together and is shrunk near the per-problem cap (Section~\ref{sec:spend}).}
  \label{tab:model}
  \centering
  \small
  \begin{tabular}{ll}
    \toprule
    Setting & Value \\
    \midrule
    Model             & Claude Opus 5.5 (\texttt{anthropic/claude-opus-5.5}) \\
    Thinking          & adaptive; summaries kept in the logs, never sent back to the model \\
    Effort            & \texttt{high}; \texttt{medium} for start proofs of 2000 or more tokens \\
    \texttt{max\_tokens} & 16{,}000 (thinking and answer together); near the cap shrunk, never below 6{,}000 \\
    Sampling          & provider defaults (no temperature or top-$p$ set) \\
    \bottomrule
  \end{tabular}
\end{table}

\paragraph{Provider.} The released harness uses OpenRouter exclusively and sends every model call to its Anthropic-compatible Messages
endpoint (\texttt{POST https://openrouter.ai/api/v1/messages}). Competition runs used Azure AI Foundry and a
subscription-based command-line client. The 47-problem run reported in Section~\ref{sec:budget} used Foundry's
Anthropic Messages endpoint. Its logs record each request, response and token count, together with the cost
calculated at OpenRouter's published rates.

\section{Budget accounting}
\label{sec:budget}

We account for model usage at OpenRouter's published rates for \texttt{anthropic/claude-opus-5.5}: per million
tokens, US\$4 for standard input, US\$20 for output, US\$5 for cache writes and US\$0.20 for cache reads.
Before each call, the ledger reserves funds against the problem's US\$3 budget at these rates. After the call,
it prices the reported token counts at the same rates and applies the settlement rule in Section~\ref{sec:spend}.
All model stages share one budget, including retries, truncated replies and calls whose candidates are discarded.

For 47 problems, we started from the original benchmark proofs and used a single US\$3 model budget per problem across all stages.
At OpenRouter list prices, the 1{,}250 model calls totaled US\$116.96, with a mean of US\$2.49 and a maximum
of US\$2.86 per problem. No problem exceeded US\$3; Table~\ref{tab:costcat} in the appendix gives the spend by category.
For the remaining 13 problems, we retained proofs generated in earlier runs.
Each of these also started from the original benchmark proof and used at most
US\$3 in model calls across all stages. The US\$116.96 total covers the
47 problems in the reported run.

\section{Reproduction}
\label{sec:reproduction}

The code is public at \url{https://github.com/Xinyu-XC/underpar} and builds on RMA~\citep{zhao2026rma};
its tag
\texttt{arena-submission-2026-11-04} is the archive we submitted to the Arena. It has a top-level
\texttt{README.md} with the exact commands and a single entry point, \texttt{scripts/run.sh}, which runs the three steps of Section~\ref{sec:approach} and writes
\texttt{work/submission.jsonl} in the Arena's upload format, together with a per-problem spend table. The
environment is pinned: Python 3.13.12 with the dependencies in \texttt{requirements.lock}, elan 4.2.4, and the
17 Lean trees at the commits in the benchmark's \texttt{version\_info} (\texttt{scripts/setup\_trees.py} builds
them and checks the PutnamBench Mathlib revisions). To run the model stages, set \texttt{OPENROUTER\_API\_KEY}.
At startup the public harness checks that the configured model identifier begins with \texttt{openrouter:}
and that the API host is \texttt{openrouter.ai}. It exits if either check fails.

\paragraph{Expected cost and time.} A full rerun allocates US\$3 per problem across 60 problems, for a total model budget of US\$180.
The model stages are tuned to use most of each problem's budget. Preprocessing has a per-problem compile budget calibrated to about four core-hours; the golf step runs all categories at once and took about three
and a half hours of wall-clock on 112 cores, plus up to 30 minutes per CSLib problem for its category search.

\paragraph{Checking without spending.} \texttt{tests/fake\_openrouter.py} stands in for OpenRouter on localhost, so
the whole pipeline can be rehearsed with real Lean and no paid model calls; the unit tests need no model, network or key.

\paragraph{Non-determinism.} Model sampling, the order in which parallel agents reach the promotion gate, compile
timeouts under machine load, and small heartbeat differences between machines all make a rerun differ from the
submitted JSONL line by line. We did not rerun the full benchmark to measure the variance of the combined score; in a
12-problem comparison, two problems run twice with identical settings differed by 24.5 and 1.5 points.


\section{Measurements}
\label{sec:dev}

This section gives the measurements behind the three contributions of Section~\ref{sec:approach}. All scores are local
scores by Equation~\eqref{eq:score}. All reported model costs use the OpenRouter list prices in
Section~\ref{sec:budget}.

\subsection{Delta conversations: more context for less money}
\label{sec:finding-delta}

Table~\ref{tab:deltacost} compares successive runs on the same 47 problems, before and after the introduction
of delta conversations. Mean input per call rose from 16{,}152 to 20{,}096 tokens (24\%), while mean input cost
fell from 3.04 to 2.75 US cents (about 10\%). In the later run, 175 input tokens per call were billed at the
standard rate, 4{,}758 as cache writes and 15{,}163 as cache reads; in the earlier run the corresponding counts
were 5{,}793, 1{,}083 and 9{,}276. Mean total cost per call was 10.13 US cents in the earlier run and 9.36
in the later run. Thinking settings and the effort rule for long proofs also changed between runs. Both can
affect model replies and hence the input to subsequent calls, so this comparison does not isolate the effect
of delta conversations.

\begin{table}[!ht]
  \caption{Mean tokens and cost per model call, by price class, without and with delta conversations (1{,}127 and
  1{,}250 calls on the same 47 problems).}
  \label{tab:deltacost}
  \centering
  \small
  \begin{tabular}{@{}lrrrrr@{}}
    \toprule
                    &                  & \multicolumn{2}{c}{Tokens per call} & \multicolumn{2}{c}{US cents per call} \\
    \cmidrule(lr){3-4}\cmidrule(lr){5-6}
    Price class     & US\$ per million & without & with & without & with \\
    \midrule
    Input, not cached &  4.00 & 5{,}793 &     175 & 2.32 & 0.07 \\
    Cache write       &  5.00 & 1{,}083 & 4{,}758 & 0.54 & 2.38 \\
    Cache read        &  0.20 & 9{,}276 & 15{,}163 & 0.19 & 0.30 \\
    \emph{All input}  &       & 16{,}152 & 20{,}096 & 3.04 & 2.75 \\
    Output            & 20.00 & 3{,}544 & 3{,}302 & 7.09 & 6.60 \\
    \midrule
    Total per call    &       &         &         & 10.13 & 9.36 \\
    \bottomrule
  \end{tabular}
\end{table}

\begin{figure}[!ht]
  \centering
  \includegraphics[width=0.76\linewidth]{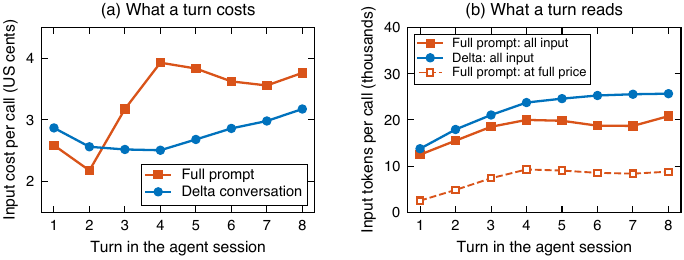}
  \caption{A call by turn of the agent session, with the full prompt and with delta conversations (same 47
  problems; turns 1 to 8, each with at least 23 calls in both runs). (a) Mean input cost. (b) Mean input tokens; the
  dashed line is the part of the full prompt billed at the standard input rate.}
  \label{fig:turns}
\end{figure}

Figure~\ref{fig:turns} breaks down the same observations by turn. With the full prompt, uncached input billed at
the standard rate rose from 2{,}540 tokens on the first turn to about 9{,}000 from the fourth turn onward.
In the delta run, mean input cost was 11\% higher on turn one and 18\% higher on turn two. From turn three
onward it was 16\% to 36\% lower, with 14\% to 37\% more input. The 234 agent sessions in the delta run
held 438 conversations, averaging 2.6 turns per conversation (Section~\ref{sec:delta}).

\subsection{Rule-based search: score without a model}
\label{sec:finding-search}

Table~\ref{tab:pre} in Appendix~\ref{app:pre} shows preprocessing on the 47 problems of Section~\ref{sec:budget}, by category. Cleaning removes 3.4\% of the proof text before the model sees it. The rule-based search cuts 12.1\% of the tokens and 7.6\% of the heartbeats, and raises the mean local
score from 33.17 to 39.76. It improves 44 of the 47 problems without a model call.

\begin{figure}[!ht]
  \centering
  \includegraphics[width=0.76\linewidth]{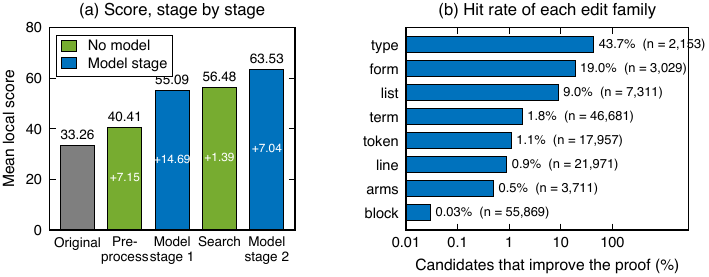}
  \caption{(a) The alternate recipe stage by stage on 18 problems; the number inside a bar is the stage's gain
  (Table~\ref{tab:stages}). (b) Hit rate of each edit family of the rule-based search; $n$ is the number of
  compiled candidates (Table~\ref{tab:yield}).}
  \label{fig:data}
\end{figure}

\paragraph{Which edits pay.} Figure~\ref{fig:data}(b) shows, for each edit family, the share of compiled
candidates that scored above the proof their search started from. It covers every single-edit candidate our
rule-based searches compiled, 158{,}682 in 150 searches of 47 problems; Table~\ref{tab:yield} in
Appendix~\ref{app:search} gives the numbers and splits them by stage.

The families differ in hit rate by three orders of magnitude. Dropping a stated type and swapping a form are 3\% of
the compiles and 44\% of the improvements; replacing a block by one closing tactic is 35\% of the compiles and 18
improvements. This is why the schedule lets the families take turns instead of ranking all candidates by the tokens
they would save, which would favour the block family, and why the block family runs last in preprocessing and is
left out of the searches that follow a model stage.

\subsection{Category-specialized agents: one agent does not fit all}
\label{sec:finding-recipes}

We compared four variants on 18 benchmark problems, three per category: the shortest, the median and the longest
original proof among those our warm-up runs had not used (one PutnamBench problem was swapped for compile time).
Each variant starts from the preprocessed proof with its own US\$3 budget per problem: \emph{model only} (one model
stage with the whole cap); \emph{model, then search} (the same, followed by the rule-based search);
\emph{alternate} (a model stage up to US\$1.50, the search, then a second model stage with the rest of the cap,
starting from the searched proof and the first stage's notes); and \emph{length first} (one model stage whose
prompt puts length before heartbeats).

\begin{table}[!ht]
  \caption{Four recipe variants on 18 problems: mean local score by category, and cost per problem. Each category
  cell is one run of three problems. The highest mean in each category is in bold.
  Appendix~\ref{app:variants} gives the activity of each variant.}
  \label{tab:variants}
  \centering
  \small
  \setlength{\tabcolsep}{4.5pt}
  \begin{tabular}{@{}lrrrrrr@{}}
    \toprule
                & Original & Preproc. & Model only & Model + search & Alternate & Length first \\
    \midrule
    Strata      & 33.33 & 37.57 & 66.41 & \textbf{66.75} & 66.71 & 65.75 \\
    CSLib       & 33.26 & 41.52 & 61.68 & \textbf{61.80} & 58.90 & 54.43 \\
    PhysLib     & 33.37 & 37.31 & 53.82 & 53.85 & \textbf{59.07} & 53.73 \\
    LeanPool    & 33.13 & 42.97 & 50.89 & 52.49 & \textbf{56.22} & 49.15 \\
    ArkLib      & 33.27 & 40.99 & 67.28 & \textbf{68.39} & 62.72 & 60.95 \\
    PutnamBench & 33.17 & 42.08 & 76.36 & 77.56 & 77.53 & \textbf{87.17} \\
    \midrule
    All 18      & 33.26 & 40.41 & 62.74 & 63.47 & 63.53 & 61.86 \\
    \midrule
    US\$ per problem           & 0  & 0       & 2.45 & 2.45 & 2.28 & 2.49 \\
    \bottomrule
  \end{tabular}
\end{table}

Table~\ref{tab:variants} shows three things. First, the four variants lie within 1.7 points of each other
over all 18 problems, but their category means differ by up to 10.8 points. Selecting the highest-scoring
variant for each category and averaging over the same 18 problems gives 66.6 points. The best single variant
on those problems scores 63.5. This comparison describes the selection sample; performance on held-out
problems remains unmeasured here. Second, alternate has the highest mean on PhysLib and LeanPool.
Length first is best only on PutnamBench, by 9.6 points, and is the lowest of the four in every other category: over
the 18 problems it raised the length term by 5.8 points more than model only and lowered the heartbeat term by 8.4.
On the three CSLib problems, length first alone scored 54.43 and model followed by search scored 61.80.
The submitted CSLib configuration combines a length-first prompt with customized foci and category search
(Section~\ref{sec:recipes}); Table~\ref{tab:variants} does not test that combination.
Third, the search after the model is cheap: it added 0.73 points per problem at no model cost and lowered no
problem's score, which is why Strata and PutnamBench, whose first recipes had no search, now end with one.

In Figure~\ref{fig:data}(a) the steps without a model give 8.5 of the 30.3 points gained, and the second model
stage still adds half as much as the first (Table~\ref{tab:stages}, Appendix~\ref{app:variants}).

\section{Conclusion}
\label{sec:conclusion}

UnderPar reuses cached conversation history across turns. Its rule-based preprocessing improved 44 of 47
proofs before the first model call, leaving the model budget for subsequent search.

\begin{ack}
The work was supported by National Institutes of Health grants R35GM152245 (C.S.M.) and subawards from U19AG056169 to C.S.M. Additional funding was provided by the National Science Foundation 1944247 (C.S.M.) and the Chan Zuckerberg Initiative 253558 (C.S.M.). The funding sources had no role in study design, data collection, analysis or interpretation of the data, writing of the report, or the decision to submit the article for publication.

This research was supported by the National Science Foundation through the ACCESS program and AWS through the
CloudBank project, which is supported by National Science Foundation grant \#1925001.
The authors declare no competing interests.
No compute or API credits were provided by a model vendor.
\end{ack}

{\small
\bibliographystyle{unsrtnat}
\bibliography{references}
}

\clearpage
\clearpage
\appendix
\setlength{\LTcapwidth}{\linewidth}

\section{Spend by category}
\label{app:cost}

Table~\ref{tab:costcat} gives the model costs of the run reported in Section~\ref{sec:budget}, by category.
The 1{,}250 calls totaled US\$116.96 at OpenRouter list prices, including billed retries, truncated replies and
calls whose candidates were later discarded. Section~\ref{sec:spend} describes how the ledger handles reservations and settlement.

Across all 47 problems, the mean spend was US\$2.49 and the maximum was US\$2.86.
A call is sent only if its reservation fits the remaining budget (Equation~\ref{eq:hold}), and below an output
bound of 6{,}000 tokens it is not sent at all (Equation~\ref{eq:fit}).

\begin{table}[ht]
  \caption{Model costs for all 47 problems, by category, in US dollars at OpenRouter list prices for
  \texttt{anthropic/claude-opus-5.5}. The mean and maximum are per problem. Category totals use per-problem costs
  rounded to the cent; the overall total uses unrounded costs.}
  \label{tab:costcat}
  \centering
  \small
  \begin{tabular}{@{}lrrrr@{}}
    \toprule
    Category & Problems & Mean & Maximum & Total \\
    \midrule
    Strata      &  9 & 2.75 & 2.82 &  24.74 \\
    PhysLib     &  7 & 1.56 & 2.82 &  10.95 \\
    CSLib       &  7 & 2.78 & 2.86 &  19.49 \\
    ArkLib      &  7 & 2.67 & 2.73 &  18.72 \\
    LeanPool    & 10 & 2.64 & 2.85 &  26.36 \\
    PutnamBench &  7 & 2.38 & 2.85 &  16.67 \\
    \midrule
    All         & 47 & 2.49 & 2.86 & 116.96 \\
    \bottomrule
  \end{tabular}
\end{table}

\FloatBarrier
\section{Preprocessing}
\label{app:pre}

Preprocessing (Section~\ref{sec:search}) runs before any model call. It first cleans the proof text and then runs
the rule-based search under a category-specific limit on compile attempts per problem. Table~\ref{tab:pre} summarises its effect by
category on the 47 problems of the run of Section~\ref{sec:budget}.

Three things stand out. Cleaning removes little text, 3.4\% overall, because most benchmark proofs carry few
comments; its use is that the model no longer reads that text on every call. The rule-based search cuts 12.1\% of
the tokens and 7.6\% of the heartbeats on average, with the largest token cuts on PutnamBench (19.2\%) and Strata
(15.5\%), whose long tactic proofs carry removable steps. PhysLib gains least (2.8\% of the tokens): three of its
seven proofs are a few tokens long and leave nothing to remove. In all, 44 of the 47 problems improve, and the mean
local score rises from 33.17 to 39.76 without a model call. The compile counts differ by
category because compile times do: the per-problem limit is calibrated to about four core-hours at the category's median compile time.

\begin{table}[ht]
  \caption{Preprocessing by category, 47 problems. ``Text'' is the share of the proof text that cleaning removes;
  ``tokens'' and ``heartb.'' are mean reductions against the original proof. Scores are mean local scores before and
  after preprocessing.}
  \label{tab:pre}
  \centering
  \small
  \begin{tabular}{@{}lrrrrrrrrr@{}}
    \toprule
                & & \multicolumn{2}{c}{Original (median)} & \multicolumn{3}{c}{Removed} & \multicolumn{2}{c}{Score} & Compiles \\
    \cmidrule(lr){3-4}\cmidrule(lr){5-7}\cmidrule(lr){8-9}
    Category    & $n$ & tokens & heartbeats & text & tokens & heartb. & before & after & per problem \\
    \midrule
    Strata      &  9 &    931 &   7{,}092 & 3.9\% & 15.5\% &  5.9\% & 33.38 & 40.52 & 1{,}751 \\
    PhysLib     &  7 &    181 & 136{,}440 & 6.2\% &  2.8\% &  6.8\% & 32.65 & 35.82 &    130 \\
    CSLib       &  7 &    391 &  27{,}587 & 1.2\% & 10.8\% &  8.5\% & 33.19 & 39.62 & 2{,}066 \\
    ArkLib      &  7 & 2{,}125 &  84{,}177 & 4.5\% &  9.5\% &  7.0\% & 33.26 & 38.77 &    340 \\
    LeanPool    & 10 & 1{,}732 &  12{,}622 & 3.9\% & 13.4\% & 10.6\% & 33.21 & 41.22 & 1{,}100 \\
    PutnamBench &  7 & 2{,}381 & 288{,}952 & 1.0\% & 19.2\% &  6.3\% & 33.25 & 41.79 &    300 \\
    \midrule
    All         & 47 & 1{,}005 &  50{,}248 & 3.4\% & 12.1\% &  7.6\% & 33.17 & 39.76 &    992 \\
    \bottomrule
  \end{tabular}
\end{table}
\FloatBarrier

\FloatBarrier
\section{The recipe variants}
\label{app:variants}

Section~\ref{sec:finding-recipes} compares four recipe variants on 18 problems, three per category: the shortest,
the median and the longest original proof among those our warm-up runs had not used, with one PutnamBench problem
swapped for compile time. Each variant starts from the preprocessed proof with its own US\$3 budget per problem. Table~\ref{tab:stages} follows the alternate variant through its stages, and Table~\ref{tab:activity}
shows what the agents did under each variant.

In the alternate variant (Table~\ref{tab:stages}) the two stages without a model give 8.5 of the 30.3 points
gained, and the second model stage adds about half as much as the first for a similar spend. Across variants
(Table~\ref{tab:activity}) agents measure about two candidates per call, and 61\% to 75\% of the measured candidates compile.
The model-plus-search and alternate variants used an average of 475 and 463 post-model search compiles per problem, respectively.

\begin{table}[ht]
  \caption{The alternate variant stage by stage, 18 problems: mean local score after each stage and its gain, and
  the money, model calls and compiles of the stage per problem.}
  \label{tab:stages}
  \centering
  \small
  \begin{tabular}{@{}lrrrrr@{}}
    \toprule
    Stage & Score after & Gain & US\$ & Calls & Compiles \\
    \midrule
    Original proofs                     & 33.26 &          &      &      &          \\
    Preprocessing (no model)            & 40.41 &  $+7.15$ & 0    & --   & 1{,}183  \\
    Model stage 1 (up to US\$1.50)      & 55.09 & $+14.69$ & 1.05 & 11.3 & 21.2     \\
    Rule-based search (no model)        & 56.48 &  $+1.39$ & 0    & --   & 463      \\
    Model stage 2 (rest of the cap)     & 63.53 &  $+7.04$ & 1.22 & 12.2 & 28.3     \\
    \bottomrule
  \end{tabular}
\end{table}

\begin{table}[ht]
  \caption{Activity of the four recipe variants of Table~\ref{tab:variants}, per problem: model calls, candidates
  the agents measured and the share of them that compiled, promotions of a new best proof, and compiles of the
  search stages.}
  \label{tab:activity}
  \centering
  \small
  \setlength{\tabcolsep}{4.5pt}
  \begin{tabular}{@{}lrrrrrr@{}}
    \toprule
                & Original & Preproc. & Model only & Model + search & Alternate & Length first \\
    \midrule
    Model calls per problem     & -- & --      & 21.9 & 21.9 & 23.4 & 20.7 \\
    Candidates measured         & -- & --      & 46.1 & 46.1 & 49.5 & 44.8 \\
    \quad of which compiled     & -- & --      & 75\% & 75\% & 68\% & 61\% \\
    Promotions per problem      & -- & --      & 10.9 & 10.9 & 10.4 &  9.1 \\
    Search compiles per problem & -- & 1{,}183 & --   & 475  & 463  & --   \\
    \bottomrule
  \end{tabular}
\end{table}

\FloatBarrier
\section{The rule-based search}
\label{app:search}

This appendix gives the numbers behind Figure~\ref{fig:data}(b) and the tactic lists of the rule-based search
(Section~\ref{sec:search}). Table~\ref{tab:yield} counts every single-edit candidate that our searches compiled,
158{,}682 in 150 searches of 47 problems; a candidate counts as better when it compiles and scores above the proof
its search started from, and 3{,}427 did. The counts leave out what is not a single edit: the 150 start proofs, 29
cleaned proofs and 252 merged candidates, of which 177 scored above their search's start. The hit rate spans three orders of magnitude, from 43.7\% for dropping a stated type to
0.03\% for replacing a block by one closing tactic. After a model stage, dropping types and swapping forms still succeed about once in three and once in seven tries.

Table~\ref{tab:packs} shows how the search was specialized. For each category we counted the tactics of its
original proofs and chose the closers from the most frequent ones, so that CSLib, whose proofs lean on
\texttt{grind}, is closed with \texttt{grind}, \texttt{simp\_all} and \texttt{aesop}, while PutnamBench is closed
with arithmetic tactics. Table~\ref{tab:yieldcat} gives the yield by category over the same candidates. PutnamBench and ArkLib have the
highest hit rates, 16.2\% and 8.2\%, and CSLib the lowest, 0.8\%: its short proofs allow single-token deletions,
which are many and rarely succeed.

\begin{table}[ht]
  \caption{Yield of the rule-based search by edit family (Table~\ref{tab:moves}), over the 158{,}682 single-edit
  candidates that were compiled. ``Better'' counts candidates that compile and score above their search's start.
  The last two columns give the rates during preprocessing of original proofs and during rule-based search
  after a model stage. The overall rate also includes category searches. A dash marks the block family omitted from post-model search.}
  \label{tab:yield}
  \centering
  \small
  \begin{tabular}{@{}lrrrrr@{}}
    \toprule
    Family & Compiled & Better & Rate & Rate in preprocessing & Rate after a model stage \\
    \midrule
    type  &  2{,}153 & 941 & 43.7\%  & 56.6\%  & 29.2\% \\
    form  &  3{,}029 & 577 & 19.0\%  & 22.7\%  & 14.4\% \\
    list  &  7{,}311 & 655 &  9.0\%  & 12.8\%  &  4.9\% \\
    term  & 46{,}681 & 829 &  1.8\%  &  2.8\%  &  1.0\% \\
    token & 17{,}957 & 189 &  1.1\%  &  1.6\%  &  0.4\% \\
    line  & 21{,}971 & 201 &  0.9\%  &  1.7\%  &  0.2\% \\
    arms  &  3{,}711 &  17 &  0.5\%  &  0.7\%  &  0.1\% \\
    block & 55{,}869 &  18 &  0.03\% &  0.03\% &  -- \\
    \midrule
    All   & 158{,}682 & 3{,}427 & 2.2\% & 4.3\% & 1.7\% \\
    \bottomrule
  \end{tabular}
\end{table}

\begin{table}[ht]
  \caption{What the tactic lists of the rule-based search were chosen from: the most frequent tactics of each
  category's original proofs, per 1{,}000 tokens, and the closers tried on every case split.}
  \label{tab:packs}
  \centering
  \small
  \begin{tabular}{@{}l>{\raggedright\arraybackslash}p{2.1in}>{\raggedright\arraybackslash}p{2.3in}@{}}
    \toprule
    Category & Most frequent tactics (per 1{,}000 tokens) & Case-split closers \\
    \midrule
    Strata      & \texttt{have} 19, \texttt{simp} 17, \texttt{rw} 14, \texttt{exact} 12, \texttt{cases} 8
                & \texttt{simp\_all}, \texttt{simp}, \texttt{grind}, \texttt{omega}, \texttt{simp [*]} \\
    PhysLib     & \texttt{simp} 21, \texttt{rw} 12
                & \texttt{simp}, \texttt{simp\_all}, \texttt{ring}, \texttt{norm\_num}, \texttt{grind}, \texttt{rfl} \\
    CSLib       & \texttt{grind} 29, \texttt{have} 26, \texttt{obtain} 10
                & \texttt{grind}, \texttt{simp\_all}, \texttt{aesop}, \texttt{simp [*]}, \texttt{omega} \\
    ArkLib      & \texttt{have} 22, \texttt{simp} 8, \texttt{exact} 6
                & \texttt{simp}, \texttt{simp\_all}, \texttt{grind}, \texttt{omega} \\
    LeanPool    & \texttt{have} 24, \texttt{rw} 14, \texttt{exact} 9
                & \texttt{grind}, \texttt{simp\_all}, \texttt{omega}, \texttt{simp [*]} \\
    PutnamBench & \texttt{have} 27, \texttt{<;>} 10, \texttt{linarith} 8, \texttt{rw} 5, \texttt{exact} 5
                & \texttt{linarith}, \texttt{nlinarith}, \texttt{norm\_num}, \texttt{simp}, \texttt{omega} \\
    \bottomrule
  \end{tabular}
\end{table}

\begin{table}[ht]
  \caption{Yield of the rule-based search by category, over the same 158{,}682 single-edit candidates as
  Table~\ref{tab:yield}: candidates compiled, candidates that scored above their search's start, and the edit family
  with the most such candidates (their number in brackets).}
  \label{tab:yieldcat}
  \centering
  \small
  \begin{tabular}{@{}lrrrl@{}}
    \toprule
    Category & Compiled & Better & Rate & Most productive family \\
    \midrule
    Strata      & 19{,}963 &     474 &  2.4\% & term (184) \\
    PhysLib     &  5{,}027 &      56 &  1.1\% & list (23) \\
    CSLib       & 49{,}025 &     377 &  0.8\% & token (187) \\
    ArkLib      &  6{,}624 &     543 &  8.2\% & type (250) \\
    LeanPool    & 74{,}833 & 1{,}457 &  1.9\% & term (540) \\
    PutnamBench &  3{,}210 &     520 & 16.2\% & type (307) \\
    \midrule
    All         & 158{,}682 & 3{,}427 & 2.2\% & \\
    \bottomrule
  \end{tabular}
\end{table}

\FloatBarrier
\section{The agents' foci}
\label{app:foci}

Each of the three agents of a problem works under one focus, a short instruction at the top of every turn that
says what kind of gain to look for (Section~\ref{sec:agents}). Table~\ref{tab:foci} lists the five foci of the
harness. Four categories use the default set, in which one agent lowers heartbeats, one shortens the proof and one
makes local edits, so that the agents do not propose the same candidates. CSLib replaces the speed focus by a
rewrite focus, because its remaining points are length, and PhysLib replaces the length focus by a profile focus,
because its proofs spend most of their heartbeats in a few tactics (Section~\ref{sec:recipes}).

\begin{table}[ht]
  \caption{The five foci an agent can take, with what each asks the agent to do, and the three that each
  category's agents take.}
  \label{tab:foci}
  \centering
  \small
  \begin{tabular}{@{}lp{0.84\linewidth}@{}}
    \toprule
    Focus & What the agent is asked to do \\
    \midrule
    speed   & cut the heartbeats of the current best without giving back its length: profile it, then replace each
              expensive automation call by a cheaper explicit closer \\
    length  & restructure for fewer tokens (term mode, one library lemma for a block, merged branches), accepting
              heartbeats when the exchange rate of Section~\ref{sec:score} says the trade pays \\
    local   & golf the current best in place: drop steps and lemma-list entries, narrow \texttt{simp} sets, use
              cheaper closers, inline single-use \texttt{have}s \\
    rewrite & design the shortest plausible proof skeleton from scratch, leave each open subgoal as a hole, check
              the skeleton, then have helper calls fill the holes \\
    profile & first find which tactics cost the heartbeats, then attack the most expensive one \\
    \midrule
    \multicolumn{2}{@{}p{0.97\linewidth}@{}}{\emph{Per category.} Strata, LeanPool, ArkLib and PutnamBench: speed,
      length, local. CSLib: length, rewrite, local. PhysLib: profile, speed, local.} \\
    \bottomrule
  \end{tabular}
\end{table}

\FloatBarrier
\section{Effort}
\label{app:effort}

The model's \texttt{max\_tokens} bounds thinking and answer together. Table~\ref{tab:effort} reports the fraction
of replies that reached the output limit in runs at effort \texttt{high}, by the length of the proof the stage started from: about one call in a hundred on proofs under
2{,}000 tokens, and almost one in three from 4{,}000 tokens. Start proofs of 2{,}000 or more tokens are therefore
golfed at effort \texttt{medium} in every category.

All other proofs stay at \texttt{high}. We also tested per-turn effort schedules, which lower the effort on later
turns of a session to buy more calls for the same money. On 12 problems they made 40\% more calls (383 against 273)
but scored 0.64 points lower per problem, so the harness does not use them.

\begin{table}[ht]
  \caption{Share of model calls at effort \texttt{high} whose reply was cut off at \texttt{max\_tokens}, by the
  token length of the stage's start proof.}
  \label{tab:effort}
  \centering
  \small
  \begin{tabular}{@{}lrrrr@{}}
    \toprule
    Start proof (tokens) & under 2{,}000 & 2{,}000--3{,}000 & 3{,}000--4{,}000 & 4{,}000 or more \\
    \midrule
    Replies cut off      & 1.1\% & 3.9\% & 10.3\% & 29.6\% \\
    \bottomrule
  \end{tabular}
\end{table}

\end{document}